\documentclass[a4paper,fleqn]{cas-sc}

\usepackage{comment}
\usepackage{float}
\usepackage{longtable}

\usepackage[authoryear]{natbib}

\def\tsc#1{\csdef{#1}{\textsc{\lowercase{#1}}\xspace}}
\tsc{WGM}
\tsc{QE}

\usepackage{booktabs}
\usepackage{siunitx}
\usepackage{tipa}
\begin{document}
\let\WriteBookmarks\relax
\def\floatpagepagefraction{1}
\def\textpagefraction{.001}

\shorttitle{Global Patterns of English}    

\shortauthors{}  

\title [mode = title]{}  



%

\author[1]{Tuukka Törö}[orcid=0009-0005-4924-3665]

\cormark[1]


\ead{tuukka.toro@helsinki.fi}

\ead[url]{}

\credit{Conceptualization, Methodology, Software, Formal analysis, Investigation, Data curation, Writing - Original Draft, Writing - Review \& Editing, Visualization}

\author[1]{Antti Suni}


\ead{antti.suni@helsinki.fi}

\ead[url]{}

\credit{Conceptualization, Methodology, Software, Writing - Review \& Editing, Visualization}


\author[1]{Juraj Šimko}[orcid=0000-0002-8693-9646]


\ead{juraj.simko@helsinki.fi}

\ead[url]{https://researchportal.helsinki.fi/en/persons/juraj-šimko/}

\credit{Conceptualization, Methodology, Formal analysis, Investigation, Writing - Review \& Editing, Visualization, Supervision, Project administration, Funding acquisition}

\cortext[1]{Corresponding author}

\affiliation[1]{organization={University of Helsinki},
            addressline={Fabianinkatu 33}, 
            city={Helsinki},
            postcode={00100}, 
            country={Finland}}

\fntext[1]{}


\begin{abstract}
Self-supervised speech models (S3Ms) have become useful tools for analyzing speech variation, yet their potential for studying global patterns in accented speech remains underexplored. We investigate the structure of second-language (L2) English accents across various first-language (L1) backgrounds as encoded in the latent spaces of S3Ms. Using a controlled dataset of read English speech, we extract and compare layer-wise representations from a pretrained and language identification fine-tuned models. We find that middle transformer layers yield accent representations whose pairwise distances correlate significantly with geographical, human genetic, and lexical distances among the speakers' background languages. Comparison with L1 speech data reveals substantial correspondence between language and accent distance structures. However, the accent representations form more cohesive clusters, potentially because controlling for linguistic content allows shared phonetic characteristics to emerge more clearly. These clusters primarily reflect areal and contact-based relationships, with their cohesion appearing to vary according to the degree to which English is institutionally established in the corresponding regions. The resulting groupings also appear to reflect geographical proximity and historical population relationships more strongly than linguistic relatedness. Phoneme-level analysis further reveals that individual segments contribute differentially to the emergent groupings, with some segments showing linguistically interpretable patterns of L1 transfer. Our results demonstrate that S3M representations capture meaningful global structure in L2 English accents, opening new avenues for large-scale speech-based studies of accent variation.
\end{abstract}


\begin{highlights}
\item S3M embeddings capture systematic variation among L2 English accents.
\item Accent embeddings reveal regional patterns consistent with L1 transfer and contact.
\item Intermediate layers capture shared L1–L2 structure without LID fine-tuning.
\item Mean-pooled accent embeddings form more cohesive clusters than L1 speech.
\item Phoneme-level analysis reveals interpretable phonetic differences between accents.
\end{highlights}

\begin{keywords}
 \sep Self-supervised speech models \sep S3M \sep Speech representation probing \sep Phonological transfer \sep Cross-linguistic transfer \sep Accent identification
\end{keywords}

\title{Global Patterns of English: Accent Variation and Language Relationships in Self-Supervised Speech Representations}

\maketitle

\section{Introduction}
\label{sec:intro}

In recent years, self-supervised speech models (S3Ms) have broadened the coverage of spoken language identification (LID) to an increasingly large number of languages across the world. Outside of industry applications, their latent spaces have emerged as a source for investigating language and dialect relationships based purely on the speech signal~\citep{toro2025exploring, toro2025neighbors}. As the models are trained on audio-only data, they can extend the scope of analyses to languages and varieties which are insufficiently described or do not have a writing system. However, their black-box nature poses challenges for interpreting which kinds of features they encode.

The present study investigates relationships between L2 English accents within the latent spaces of S3Ms, exploring both models pretrained on vast amounts of speech data using self-supervised learning objectives and those subsequently fine-tuned for  LID task~\citep{pratap2024scaling}. We examine the extent to which the latent spaces reflect geographical, human-genetic and language-family relationships, and compare the emergent patterns observed among L2 English accents with those found among the corresponding L1 languages. We conduct these analyses using representations of individual recordings, accent varieties, and speech segments.

Due to its spread across the globe, English is an ideal testbed to investigate contact effects and L1 transfer to L2 speech globally. A foundational theory of world Englishes proposed by Braj Kachru \citep{kachru1985standards, kachru1986alchemy} categorizes varieties into three concentric circles. The inner circle consists of L1 varieties in countries where English is the dominant language, such as the UK and USA. Some of these varieties are norm-providers that present as models of the English language. The Outer circle consists of varieties in countries where English is not a native language but due to colonial history, it is used institutionally, such as in Nigeria, India and Singapore. In the outer circle, speakers can be functionally native and these varieties may develop their own norms and models. The third, Expanding circle consists of Englishes spoken in countries where English has no official status but is used as a \textit{Lingua Franca}, such as in Finland or China. These varieties are considered to be norm-dependent, following a model of, e.g., American or British English. While they may follow the norms of an L1 variety, local Englishes tend to go through a process of nativization where English adopts linguistic patterns from the L1. Within-variety variation (not explicitly addressed in this paper) may also contribute to the differences observed between L2 English accents. For example, some speakers of the same Expanding circle variety may be more tuned-in with American culture--and influenced by an American model of English--while some other speakers may have studied abroad in the UK and adopted a model of British English.

Many L2 Englishes in the Expanding Circle can be conceptualized as \textit{similects}, which emerge through parallel processes of L1 influence among speakers with shared linguistic backgrounds, rather than through interaction between these speakers in English~\citep{mauranen2014lingua}. In English as a Lingua Franca (ELF) interactions, speakers of different similects come into contact, potentially facilitating the diffusion of linguistic features across L2 English varieties. Given the widespread use of English in tourism, higher education, and international business, such interactions could contribute to regional patterns of convergence among L2 Englishes, potentially giving rise to \textit{Sprachbund}-like configurations of English varieties. Sustained contact may also contribute to the emergence of more established L2 English varieties with their own linguistic norms. One example is Euro-English, whose potential emergence as a distinct European variety has been proposed but remains debated~\citep{modiano2001european,mollin2006euro}. The present study revisits the broader question of regional similarities among L2 English varieties by examining their relationships in speech-based representations.

The methodology adopted in this study builds on several earlier approaches. \citet{bartelds2022neural} investigated S3M representations of L1 and L2 English speech and showed that pronunciation distances computed from intermediate hidden layers strongly correlate with human judgments of native-likeness when comparing L2 English speakers against native American English references. More recently, \cite{bafna2025lid} suggested that S3Ms fine-tuned for LID function essentially as accent identifiers and their decisions seem to be based on phoneme inventories and short phonotactic features; behavior which may be amplified by pooling over all time-steps of the input utterance into a single vector for classification.

Furthermore, various studies in native language identification (NLI) have found that speakers' L1s can be identified from L2 English speech: \cite{krishna2019automated} used MFCCs to identify the native languages of speakers of Kannada, Tamil and Telugu from their English speech while other studies have employed various machine learning approaches to identify the L1 backgrounds of speakers of European and Asian languages \citep{abad2016exploiting, shivakumar2016multimodal, qian2017improving}.

Written L2 language has also been found to contain strong traces of L1 linguistic structure. It has enabled phylogenetic and typological relationships between the L1s to be derived from text written by non-native English speakers \citep{berzak2014reconstructing, nagata2013reconstructing} and from translations to English \citep{rabinovich2017found}. On the other hand, as far as we know, there have been no typological or text-based quantitative studies on L2 Englishes with a global scope; the related quantitative research has focused on established English varieties and creoles \citep{worldenglishes_lex, szmrecsanyi2009morphosyntax}. Furthermore, such cross-linguistic analyses in the realm of speech are scarce, and to the best of our knowledge, there are yet no studies investigating the relationships between L2 accents derived purely from speech and comparing them with linguistic relationships among corresponding L1s. The present study addresses this gap by examining the linguistic and geographical relationships among L2 English accents based on patterns emerging from their acoustic-phonetic characteristics.

The dataset used for the L2 accent analyses contains a single paragraph read by all speakers. This limits the features that the models can rely on, as differences in our data are driven solely by phonetic variation and lack the lexical, phonological and phonotactic differences that can inform the S3M-based relationship patterns derived from L1 speech. We investigate whether the accent space constrained in this way still captures meaningful relationships, broadly similar to those previously observed for languages by \citet{toro2025neighbors}, despite the limited linguistic information and considerably smaller variation present in the L2 accent database.

S3M models pretrained with a contrastive masked target task exhibit behavior where first layers encode low-level acoustic features, middle-layers more abstract segmental, prosodic, and language discriminative information, and later layers local contextual information correlating with early layers, in an autoencoder-like fashion~\citep{pasad2021layer, xue2024sshr, gubian2025analyzing}. The middle layers have been shown to contain word ID and semantic information, of which sentence-level semantic similarity is still represented in mean-pooled utterance-level representations~\citep{pasad2024self}. For the LID models, the later layers keep and potentially accentuate the language specific characteristics of the recordings.

We will evaluate whether similar observations hold for the English accent recordings where the emergent patterning cannot be attributed to structural and lexical similarities and differences between the underlying languages. We will also analyze which layers of the pretrained and LID models yield the most interpretable patterns in terms of the established language family relationships as well as geographical and genetic distributions, and compare the patterns with those yielded by corresponding layers for the underlying L1s.

The uniform linguistic content of the L2 data allows us to compare S3M representations of individual segments and analyze them individually as a potential source of observed similarities and differences. We evaluate how different segments contribute to the overall L2-based grouping, and discuss how the observed segment-based relationships reflect the influence of L1s on English accents.

While previous research has shown that LID models essentially function as accent identifiers, and it is possible to identify L1s from L2 accents, the aim of these studies was to increase ASR, LID and NLI accuracy in technological applications. Our contribution is an investigation into these phenomena from the perspective of language variation on a large scale, evaluating embedding distances against phylogenetic, geographical and human genetic similarity. In addition, we show how specific segmental features are encoded and investigate their contribution to linguistic similarity exhibited in these models.

\section{Data and method}\label{sec:data}

\subsection{Speech material}

As the primary source of data, we use the Speech Accent Archive (SAA)~\citep{weinberger2015speechaccentarchive}. It consists of recordings of the following English paragraph read by speakers from a large number of L1 backgrounds:
\bigskip
\begin{quote}
\textit{Please call Stella. Ask her to bring these things with her from the store: Six spoons of fresh snow peas, five thick slabs of blue cheese, and maybe a snack for her brother Bob. We also need a small plastic snake and a big toy frog for the kids. She can scoop these things into three red bags, and we will go meet her Wednesday at the train station.}    
\end{quote}
\bigskip

The uniform linguistic content limits the sources of variation, namely to cross-linguistic transfer into realizations of a set of phonemes, and potentially phonotactic constraints and prosody. It also enables us to investigate the language relationships using representations extracted both from the whole utterance as well from each phoneme separately. 

As a secondary data source, we use the test set of the Common Voice (CV) 16.1. dataset~\citep{ardila2020common} containing speech in the corresponding L1 languages to compare with the L2 accents.

\cite{toro2025neighbors} found that between-language relationships in CV (using an S3M LID-finetuned model ~\citep{alumae2022pretraining}) become robust to inter-recording variation as sample size increases towards 50, and being relatively stable already with about 20 samples. However, the SAA only contains 9 languages with at least 50 speakers (16 languages with 50 samples if we count samples after splitting the recordings into shorter chunks). As evaluating inter-recording robustness was not in the scope of this study, in order to include as many languages as possible but to still level out possible speaker traits, we only used languages with at least 5 speakers in SAA and refrained from performing detailed analyses of individual varieties. The L2 speakers in SAA have varying ages of onset for English learning. Some may have spent extensive time in English speaking countries and have native-like accents. However, for the same reason, we did not filter speakers based on the linguistic metadata. These choices might influence specific outcomes of this study. 

91 languages in SAA remained after applying our exclusion criteria, and 50 of these were included in both the CV and SAA datasets; all these languages are listed in Table \ref{tbl:list_of_languages} in the appendix. CV is a much larger dataset, so we sampled up to 100 samples from each language, regardless of speaker. All languages except Afrikaans (29) and Macedonian (50) had at least 100 samples in CV. We paired each accent/language with an ISO code, membership to language family and geographical subregion. Due to the over-representation of Indo-European languages in our datasets, we further split those into subfamilies.

The S3Ms had been trained with maximum 15 second audio files. In order to analyze accent/language relationships in general and on the level of specific segments, we obtained \textit{recording-level} and \textit{phoneme-level} representations. For extracting comparable recording-level representations, we clipped all longer audio files in SAA and CV into as many 15 second recordings as possible. In order to extract phoneme-level representations from SAA (see below for details), clipping was done at the ends of sentences. The audio files were converted to mono, down-sampled to 16~kHz and loudness normalized to $-23$~LUFS.

\subsection{Methods}

\subsubsection{S3Ms}

We investigated latent representations from the pretrained \textit{MMS-1b} model, and two models fine-tuned for LID on the MMS-1b: \textit{MMS-lid-256} and \textit{MMS-lid-4017}~\citep{pratap2024scaling}. The LID models were fine-tuned with 256 and 4017 languages, respectively. \textit{MMS-1b} model is based on the Wav2Vec 2.0 architecture consisting of a convolutional neural network (CNN) feature encoder that transforms raw waveform into continuous representations for a 48 layer transformer network. They are pretrained by contrasting masked quantized feature encoder outputs and fine-tuned for LID by mean-pooling the output representations over-time and feeding these to a classifier head. The MMS pretraining data consists of 1,406 languages for a total of 491K hours of speech. Most of the data comes from the VoxPopuli corpus of European Parliament speeches in 28 languages (371K hours), the Multilingual LibriSpeech corpus of read books in 8 European languages (55K hours), and the MMS-lab-U corpus of read passages of the bible in 1,362 languages (55K hours). The training data also includes Voxlingua-107 corpus of audio collected from YouTube videos in 107 languages (5.3K hours), BABEL corpus of telephone conversations in 17 Asian and African languages (1K hours), and the Common Voice corpus of read speech in 89 languages (8.8 hours). The majority of the language coverage comes from the MMS-lab-U dataset that consists of bible passages, often read by a single speaker and containing background music. LID fine-tuning for MMS was scaled to 4,017 languages by including languages where only the audio from religious speech and songs is available without the corresponding text.

For both the CV and SAA datasets, we extracted 1,280 dimensional embeddings from the CNN output and each of the 48 transformer blocks for each model. For each input utterance, we mean pooled the embeddings over-time to obtain \textit{recording-level representations}. The representations were then standardized by z-scoring the individual dimensions: each dimension was centered by first subtracting its mean and then scaled by dividing by its standard deviation. We then computed centroid representations for each variety (language or accent) to derive \textit{variety-level representations} and created embedding distance matrices between the varieties for each hidden layer of the three models using cosine distance. This resulted in distance matrices for both datasets from each of the three models' 49 layers.

\subsubsection{Evaluation metrics}

Using the ISO codes, we obtained pairwise distances to evaluate the embedding matrices against geographical, language genealogical, and human genetic (FST) distances. The genetic distances serve as another metric of contact in addition to geography since geography may not always reflect linguistic similarity due to, for example colonial history. For example, Afrikaans is spoken geographically far from the related Germanic languages, but the population is likely relatively close genetically to Dutch speakers.

The geographical coordinates were obtained from Glottolog (\url{https://glottolog.org/}) and the distances were transformed with exponential decay. The decay transformation converts geographic distance $d$ (in km) into a bounded measure using $1-e^{-d/\lambda}$, where $\lambda$ is the decay parameter (set to 1,000 km). The measure increases rapidly for nearby locations but gradually approaches 1 for distant locations,  reflecting the assumption that linguistic interaction declines with geographic separation and that additional distance becomes less consequential beyond the effective reach of language contact. As a proxy for language genealogical distance, we used lexical distances obtained from ASJP~\citep{wichmann2025asjp}. ASJP provides Levenshtein Distance Normalized Divided~\citep{bakker2009adding} measurements between languages based on the similarity of core vocabulary – which has been found to reflect linguistic phylogeny~\citep{pompei2011accuracy}. The human genetic distances were obtained from the GeLaTo dataset~\citep{barbieri2022global}. GeLaTo provides genetic distances between speaker communities by matching genetic populations with the main languages spoken by their people. Of the 50 languages in common between CV and SAA, GeLaTo included distances for 27 languages.

\subsubsection{Layer Probing}

For each model layer, we obtained silhouette scores for the recording-level representations with respect to language and accent clusters, respectively. Silhouette score is a metric that lets us evaluate how well data is clustered, and combines two measures, \textit{cohesion} and \textit{separation}. For each data point, cohesion is its mean distance to other points in the same cluster, while separation is the smallest mean distance to points in any other cluster. The silhouette coefficient compares these two measures, ranging from $-1$ to $1$, with higher values indicating better-defined clusters. The overall silhouette score is the average
coefficient across all data points. A positive silhouette coefficient indicates that a point is, on average, closer to other points in its own cluster than to those in the nearest alternative cluster, whereas a negative coefficient indicates the opposite. The silhouette score of an individual cluster is the average coefficient of its members, while the overall silhouette score is obtained by averaging the coefficients across all data points~\citep{rousseeuw1987silhouettes}.

Next, to evaluate how similar accent and language distances are within the models, we computed Pearson correlation coefficients between the distance matrices of accents and languages across the hidden layers. To understand where and to what extent accent and language relationships emerge--and whether this happens on the same layers for both--we extracted correlations for both accents and languages with geographical, human genetic, and lexical distances.

\subsubsection{Accent analyses}

In order to further investigate the similarity between the accents and the background languages, we combined the recording-level representations of SAA and CV from the optimal model and layer. We then transformed the latent space into two dimensions with T-SNE. T-SNE is a dimensionality reduction technique that aims to preserve local structure. As such it is useful for visualizing which points in space are nearest to each other \citep{van2008visualizing}.

To derive a ``phylogenetic'' tree of accents, we applied Hierarchical Agglomerative Clustering (HAC) using the unweighted pair group method with arithmetic mean (UPGMA) and cosine distance to all English accents. HAC is a bottom-up clustering technique that initially treats each point as its own cluster. At each step UPGMA merges the two clusters with the smallest average pairwise distance,
creating a hierarchical tree structure \citep{virtanen2020scipy}. The HAC tree will show us how well the model encodes both fine-grained relationships and a global linguistic structure.

To quantitatively evaluate the resulting hierarchical structure, we partitioned the HAC dendrogram by cutting the tree at different heights, yielding between 2 and 15 clusters. For each partition, we assessed agreement with linguistic (language subfamily) and geographical (subregion) classifications using the Adjusted Rand Index (ARI) and Normalized Mutual Information (NMI). We also computed the mean silhouette score to evaluate cluster cohesion and separation, selecting the partition with the highest score as the emergent clustering to be further analyzed.

\subsubsection{Phoneme Level Analyses}

As the SAA corpus contains a single read paragraph, we were able to analyze accent relationships on the phoneme level in order to better interpret our results. Transformer models employ multi-head attention and representations at each time step are based on their surrounding context. As such, a realization of a single phoneme is encoded in the environment it is uttered, and it is not clear how much specific segments vary in what kind of accent or language relationships they encode. It may well be that each representation contains a separate language signal which would limit the feasibility of using S3Ms for linguistic analyses.

\begin{table} \centering \small \begin{tabular}{p{2.5cm}lp{2.5cm}l} \hline \textbf{Phoneme (count)} & \textbf{Description} & \textbf{Phoneme (count)} & \textbf{Description} \\ \hline \multicolumn{4}{l}{\textbf{Vowels}} \\ i\hfill(11) & close front unrounded vowel & \textipa{I}\hfill(12) & near-close front unrounded vowel \\ \textipa{E}\hfill(4) & open-mid front unrounded vowel & a\hfill(11) & open front unrounded vowel \\ \textipa{@}\hfill(8) & mid central vowel (schwa) & \textipa{3}\hfill(1) & open-mid central unrounded vowel \\ u\hfill(3) & close back rounded vowel & \textipa{U}\hfill(1) & near-close back rounded vowel \\ \textipa{O}\hfill(4) & open-mid back rounded vowel & \textipa{6}\hfill(6) & open back rounded vowel \\ \textipa{2}\hfill(1) & open-mid back unrounded vowel & & \\ \hline \multicolumn{4}{l}{\textbf{Consonants}} \\ p\hfill(5) & voiceless bilabial plosive & b\hfill(9) & voiced bilabial plosive \\ t\hfill(9) & voiceless alveolar plosive & d\hfill(4) & voiced alveolar plosive \\ k\hfill(9) & voiceless velar plosive & g\hfill(4) & voiced velar plosive \\ t\textipa{S}\hfill(1) & voiceless postalveolar affricate & f\hfill(6) & voiceless labiodental fricative \\ v\hfill(3) & voiced labiodental fricative & \textipa{T}\hfill(4) & voiceless dental fricative \\ \textipa{D}\hfill(7) & voiced dental fricative & s\hfill(14) & voiceless alveolar fricative \\ z\hfill(12) & voiced alveolar fricative & \textipa{S}\hfill(3) & voiceless postalveolar fricative \\ m\hfill(4) & voiced bilabial nasal & n\hfill(13) & voiced alveolar nasal \\ \textipa{N}\hfill(3) & voiced velar nasal & w\hfill(5) & voiced labiovelar approximant \\ r\hfill(9) & voiced alveolar approximant & l\hfill(9) & voiced alveolar lateral approximant \\ \hline \end{tabular} \caption{Phoneme inventory, counts for each phoneme in the transcript, and articulatory descriptions.} \label{tab:phoneme_inventory} \end{table}

Thus, for the optimal model and layer, we extracted representations for all phones individually. For this, we first transcribed each utterance from SAA with Whisper large-v2 model \citep{radford2022whisper} and discarded utterances with over 5\% word error rate in order to remove outliers based mainly on reading fluency, resulting in 73 languages with at least 5 speakers. Then, using the Montreal Forced Aligner (MFA) \citep{mcauliffe26_interspeech} with its default English pronunciation lexicon, we aligned the utterances of the paragraph, determined the mid-point for each phoneme, and extracted representations at those points. We left out diphthongs and phones that were incorrectly transcribed by the MFA. These omissions are denoted by brackets in the transcription below. The IPA transcription provided a large set of phones that are not contrastive in English. Thus, we simplified the transcription as follows based on the phoneme inventory of Southern Standard British English (see Table \ref{tab:phoneme_inventory} for the resulting set of phonemes) and joining long and short vowels into a single phoneme:

\bigskip

\textipa{pli:z kO:l stEla. a(sk) (h)3: (tU) brIN Di:z TINz wID (h3:) fr6m D(@) stO:r. sIks spu:nz 6v frES sn(oU) pi:z f(aI)v TIk slabs 6v blu: tSi:z an(d) m(eI)bI @ snak f(O) (h3:) br2D@ b6b. wi: Ols(oU) ni:d @ smO:l plastIk sn(eI)k an(d) @ bIg t(oI) fr6g f6 D@ kIdz. Si: kan sku:p Di:z TINz IntU Tri: rEd bagz an(d) wi: wIl g(oU) mi:t (h3:) wEnzd(eI) at D@ tr(eI)nst(eIS@n)}.

\bigskip

We then averaged each phone-representation into \textit{accent-phoneme representations}, i.e., one representation for each phoneme-accent combination.

For the phoneme level analyses, we obtained Pearson correlation coefficients between accent distances for each phoneme and geographical, lexical, and human genetic distances. Accent-phoneme relationships were subsequently analyzed by calculating positive silhouette support for each phoneme with respect to the best emergent clustering obtained using HAC-based method described above and visualized with UMAP transformation.

\section{Results}\label{sec:results}

Table \ref{tab:distance_correlations} lists correlations between the geographical, lexical, and human genetic distances for the languages shared between CV and SAA. The correlation between geographical and genetic distances is the highest, reflecting the tendency for geographically close populations to be genetically similar. Correlations between lexical and geographical distance is the second highest. Unrelated languages are often spoken in geographically nearby areas, such as Dravidian and Indo-Iranian languages and Slavic and Uralic languages, while related languages may be spoken by peoples far away from each other, such as Dutch and Afrikaans. Correlation between lexical and human genetic distances is significantly lower than the first two. Genetically dissimilar peoples still often speak languages that are related to each other, such as Indo-European languages spoken in Europe and South Asia, while genetic mixing occurs in physical contact. Genetically related peoples may speak completely unrelated languages, as exemplified by Hungarian and Slovak.

\begin{table}[t] 
\centering 
\caption{Pearson correlations between distance matrices.} \label{tab:distance_correlations} 
\begin{tabular}{llc} \hline \textbf{Matrix 1} & \textbf{Matrix 2} & \textbf{Correlation} \\ \hline Geographic & Lexical & 0.49 \\ Geographic & Genetic & 0.56 \\ Lexical & Genetic & 0.35 \\
\end{tabular} 
\end{table}

\subsection{Layer-wise probing}

\begin{figure}[ht]
    \centering
    \includegraphics[width=0.5\textwidth]{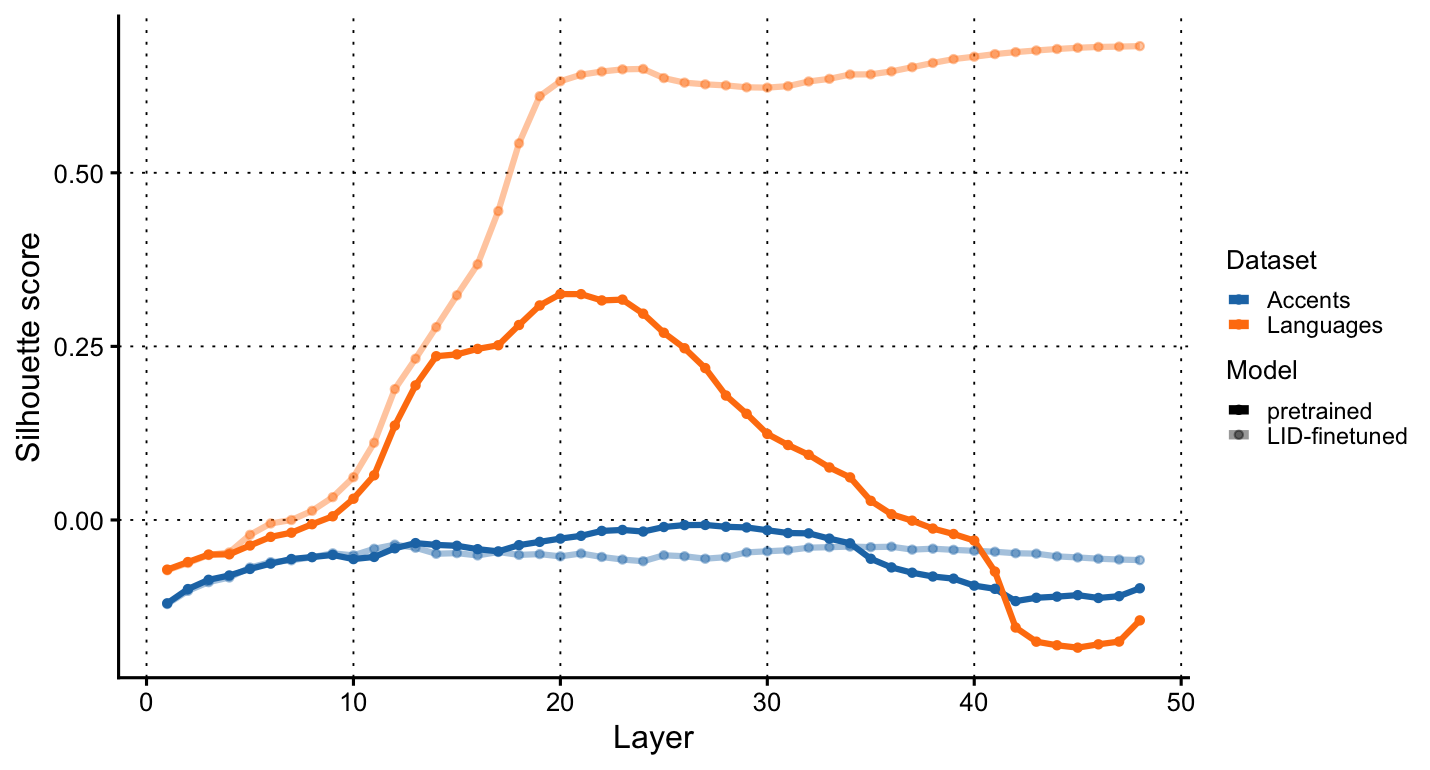}
    \caption{Layer-based silhouette scores for clustering recordings by varieties: languages for CV recordings (languages) and L1 languages for ACC recordings (Accents).}
    \label{fig:silhouettes}
\end{figure}

Before investigating the variety-level representations, we focus on the embeddings obtained for individual recordings, mean-pooled and normalized. Figure~\ref{fig:silhouettes} shows silhouette score values for recording-level clusters by their respective languages, for CV and SAA databases and for \textit{mms-1b} (pretrained) and \textit{mms-lid-256} (LID-finetuned) models. The \textit{mms-lid-4017} model had comparable but slightly lower results than \textit{mms-lid-256}. For readability purposes, only \textit{mms-lid-256} was included in the analyses. 

The embeddings show moderately strong clustering structure for CV dataset, particularly for mid-layers for the (highly multi-lingual) pretrained model indicating its ability to discriminated between languages even without LID-finetuning. As expected, the silhouette scores for the mid- and late-layers of the LID-model are substantially higher, due to the model's training objective to classify recordings based on languages. The SAA recordings, on the other hand, demonstrate low silhouette score values close to and below 0, indicating highly overlapping clusters for the accents. This is to be expected in particular for the LID-model that should, according to its training objective, classify all the recordings as English.

\begin{figure}[ht]
    \centering
    \includegraphics[width=0.5\textwidth]{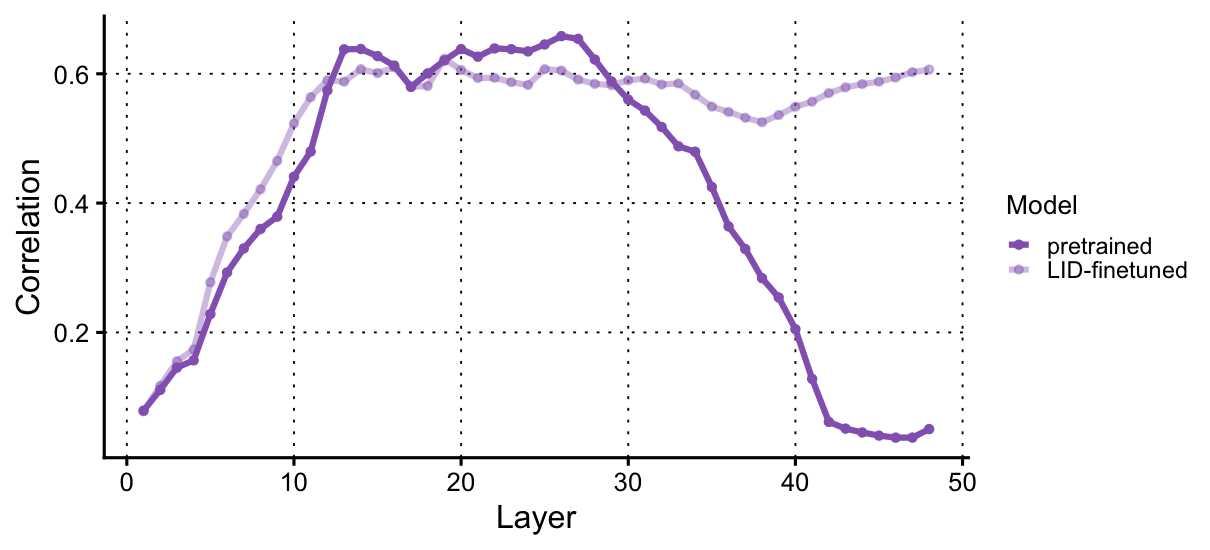}
    \caption{Layer-by-layer Pearson correlation between distances among variety-level embeddings from CV and SAA corpora.}
    \label{fig:cv_acc}
\end{figure}

Despite these qualitative differences in terms of clustering individual recordings based on underlying languages, there is a substantial correlation between distances among variety-based representations (normalized language means of recording-based embeddings) obtained from CV and SAA. As shown in Figure~\ref{fig:cv_acc}, the inter-accent distances correlate with distances among the corresponding background languages particularly for mid-layers (13--28th layers), and the correlation in this range is somewhat higher for the pretrained model embeddings than for the LID-finetuned one. This is consistent with the observation made in the previous studies that these layers encode language discriminative information among other more abstract aspects of speech.

\begin{figure}[ht]
    \centering
    \includegraphics[width=0.9\textwidth]{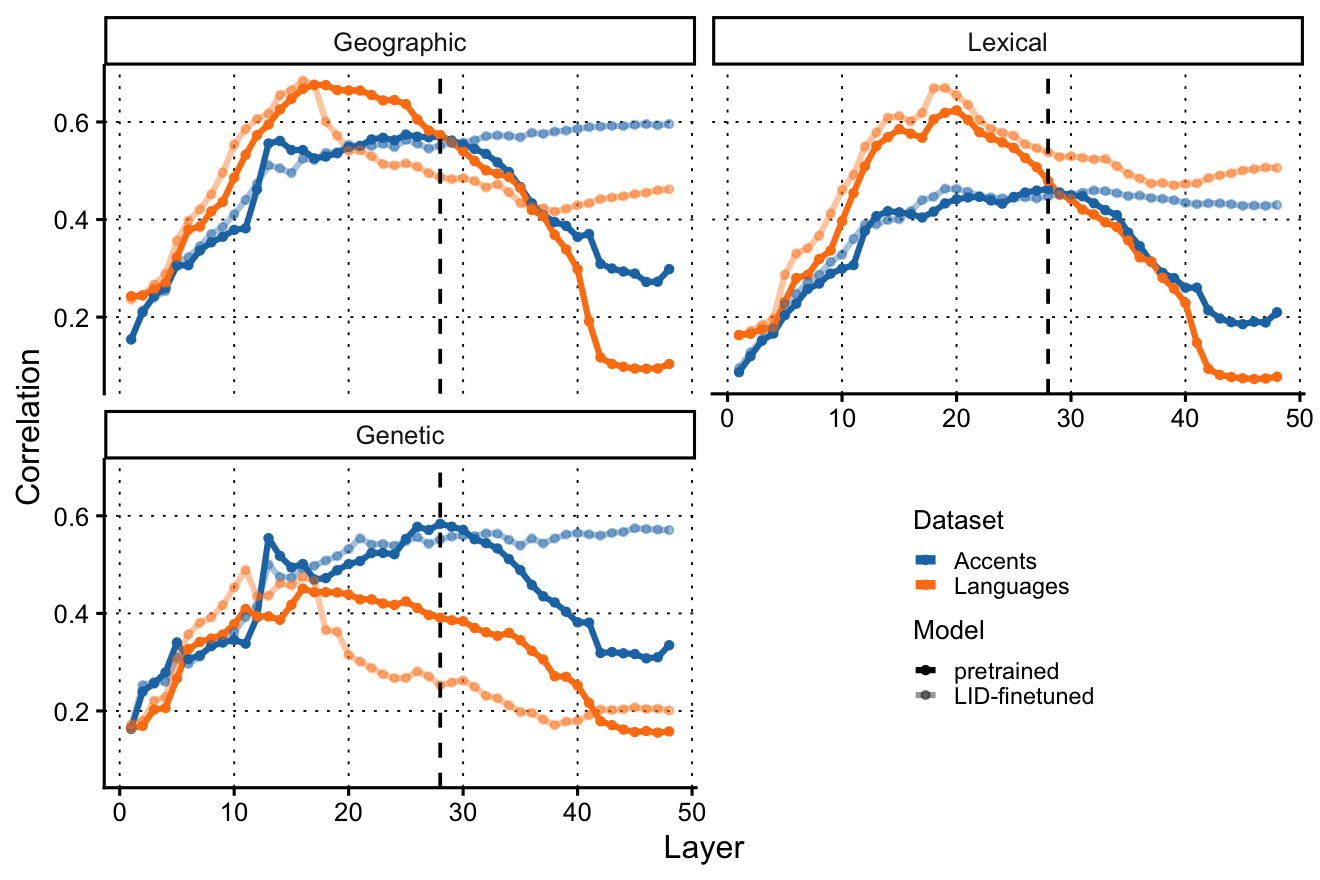}
    \caption{Pearson correlations across layers. Geo-emb correlation uses exponential decay with spatial decay parameter at 1000~km. The vertical lines denotes the best layer for each model based on the average correlation coefficient between accents embedding distances and corresponding geographic, lexical, and human genetic distances.}
    \label{fig:correlations}
\end{figure}

Figure~\ref{fig:correlations} depicts correlations between variety-based embedding distances and geographical, lexical and human genetic distances. Similar to the correlations between accents and languages, correlations between embedding distances and geographical, lexical and genetic distances, are highest at mid-layers for both models. For the pretrained model, all of these correlations deteriorate significantly towards the later layers. This happens in the LID fine-tuned model as well but to a lesser extent. 

With geographical, lexical, and genetic distances, both models exhibit comparable correlation values. For the LID model, the discriminative fine-tuning seems to start to take a negative effect on geographical and genetic correlation already after the 16-17th layers as the correlations start becoming lower. When comparing the datasets, correlations with geographical and lexical distances are higher for languages than for accents for both models, while correlation with genetic distances is higher for accents.

We determined the optimal layer for our analysis based on the mean correlation between accent embeddings and lexical, geographical and genetic distances. For the \textit{mms-lid-256} model it was the 20th, and for the pretrained model, the 28th layer. The pretrained model had the highest average correlation between embedding distances and lexical, geographical and genetic distances. The vertical bars in the subplots represent the 28th layer.

All subsequent analyses were done with the 28th layer of the pretrained model. In addition to the slightly higher correlations, the model choice decision stemmed from the preference of minimal human bias on the model. The LID models are already affected by what we consider as languages. The pretrained models are not influenced by the language labels used for LID fine-tuning, although the pretraining objective may encourage the encoding of language-specific patterns that support language discrimination, and possible biases may still arise from the unbalanced nature of the training data (e.g., over-representation of European languages).
 
\subsection{Accent analyses}

The analyses above show a general picture of how well the accents seem to reflect language relationships, genetics and geography. To investigate how well both fine-grained relationships and overall global linguistic patterning can be derived from the accents, we ran HAC on the variety-level representations extracted from the 28th layer of the pretrained model for all languages available in SAA database.

\begin{figure}[ht]
    \centering
    \includegraphics[width=0.9\textwidth]{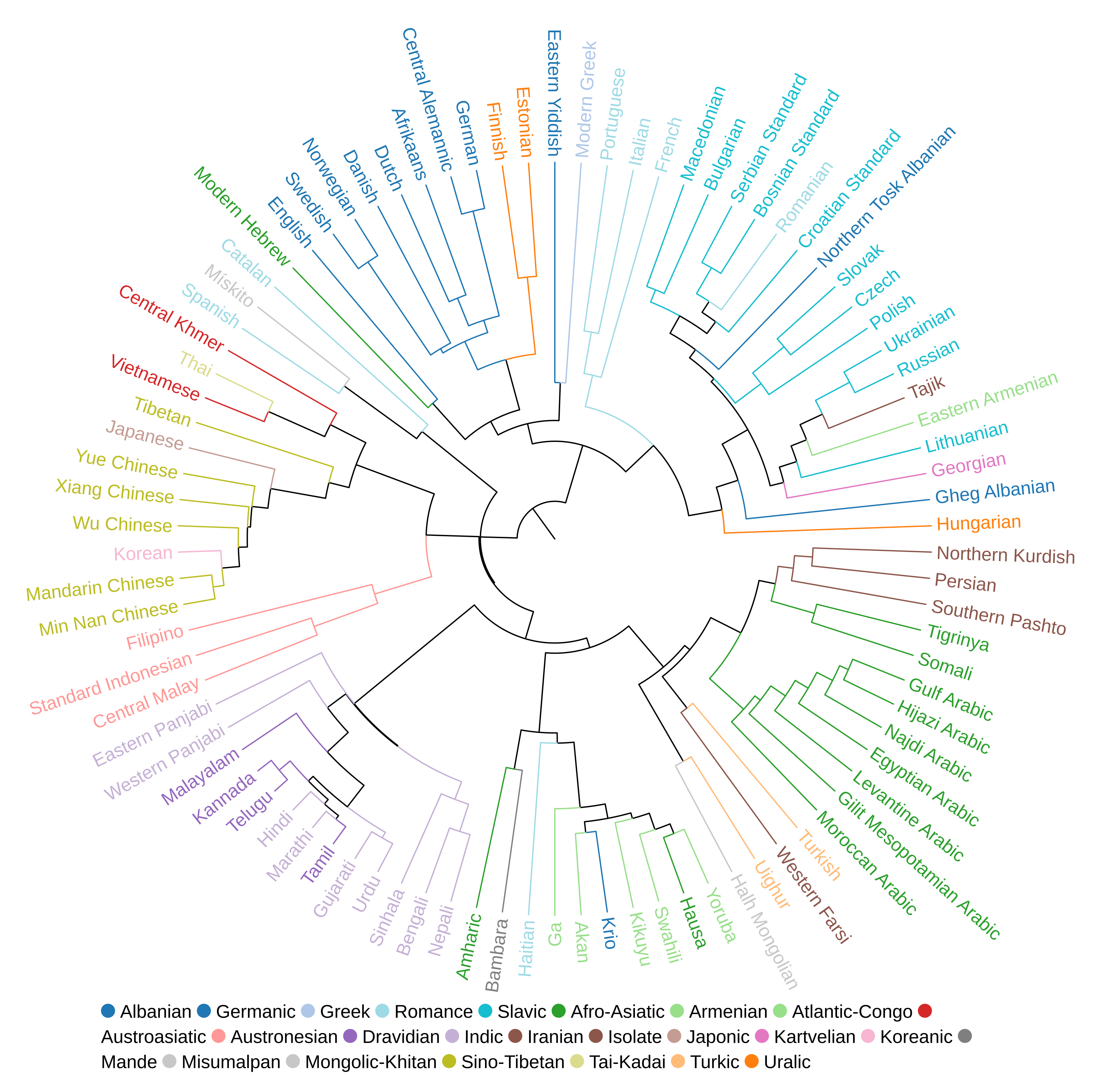}
    \caption{Dendrogram of the English accents (SAA) obtained with HAC. Leaves are colored by language family.}
    \label{fig:accent_dendrogram}
\end{figure}

Figure \ref{fig:accent_dendrogram} shows the resulting dendrogram. Leaves are colored by language families. Relationships between languages based on the English accents are strikingly faithful to geographic proximity. The top split is between European and (mostly) non-European languages. Within the European languages, the Northern European languages including Germanic languages and Uralic languages (Finnish and Estonian) cluster together. This cluster includes also Greek together with Yiddish as outliers. Rest of the European languages are in in the other cluster. Italian, Portuguese and French cluster together and then with Slavic and other languages spoken in Eastern and Southeastern Europe. However, Spanish and Catalan are not in the European cluster but cluster with Miskito, Misumalpan language spoken in Central America. The non-European cluster is divided further into an East and Southeast Asian cluster and another large cluster containing South Asia, West Asia and North Africa. East and Southeast Asian cluster has a separate sub-cluster for Filipino, Indonesian and Malay, which are all Austronesian languages. The other cluster has Chinese languages, Tibetan, Japanese, Korean, as well as Khmer, Thai and Vietnamese –- the latter three forming their own sub-cluster. The South Asian, West Asian and African cluster is divided into a South Asian, mostly Sub-Saharan African (including Haitian Creole and Krio), and North African and West Asian clusters.

\subsection{Accent clustering}

When applied to SAA recordings, the LID models predominantly classify them correctly as English. For \textit{mms-lid-256} the accuracy of classifying the accents as English was 80.73~\% and for \textit{mms-lid-4017} somewhat lower 76.86~\% (see Figure \ref{fig:lid_accuracy} in the Appendix for a world map with accuracy per accent for \textit{mms-lid-256}). While this suggests a tighter structure of the S3M based embeddings for the accents compared to the languages (cf. Figure~\ref{fig:silhouettes}), our analysis presented above shows that at least on the variety level the internal structure of the L2 accent embedding cluster reflects relationships interpretable in terms of the underlying L1s (Figs.~\ref{fig:cv_acc}--\ref{fig:accent_dendrogram}). 

\begin{figure}[htbp]
    \centering
    \includegraphics[width=0.9\textwidth]{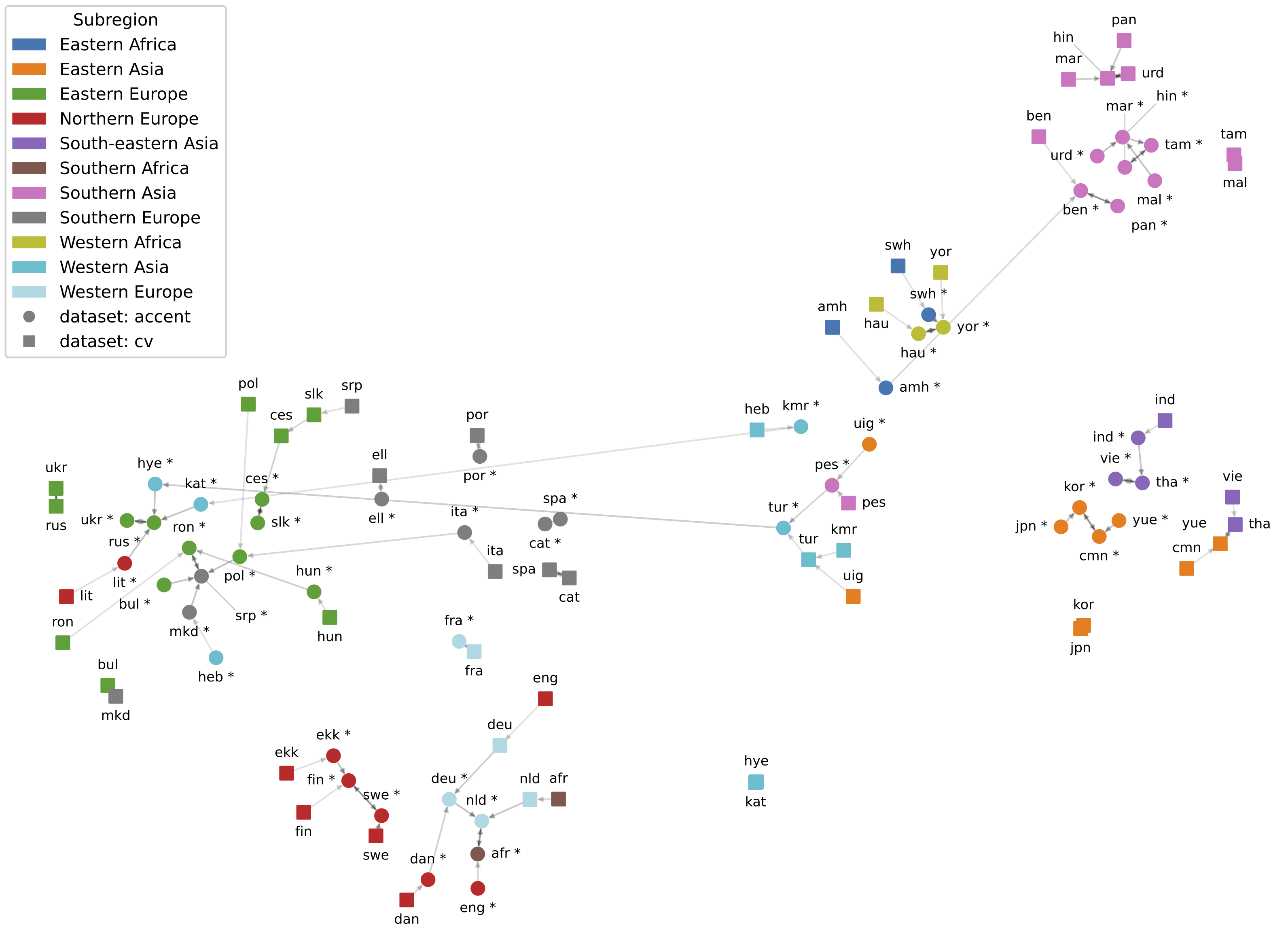}
    \caption{Common voice data and English accents in the same space (both separately mean centered). Grey lines to the nearest neighbor for each data point in cosine distance. Colored by UN M49 regions.}
    \label{fig:accents_langs_tsne}
\end{figure}

To reveal the structure present in SAA and compare it with relationships between CV languages, we mean centered the two datasets separately.
Figure \ref{fig:accents_langs_tsne} shows the separately centered variety-level accent and language embeddings jointly in a two dimensional T-SNE space with the structure derived from cosine distances between embeddings.  
In most cases, the L2 accent is located near the L1 language representation. Generally, the closest neighbor for an L1 is its respective L2 accent (see e.g., French, Greek, Hungarian, Portuguese, Turkish, Western Farsi, Bengali, and Indonesian). This relationship is, however, not symmetrical: despite the separate centering, the nearest neighbor for most L2 accents is in fact another L2 accent, usually of a (geographically) related L1.

Overall, the joint embeddings space shows emergent clusters based on geographical (highlighter in the figure) as well as linguistic relationships. The accent embeddings mostly form centers of these clusters and language embeddings their periphery, indicating greater similarity between L2 accents \textit{within the individual clusters} compared to their underlying L1s.

\begin{figure}[htbp]
    \centering
    \includegraphics[width=0.9\textwidth]{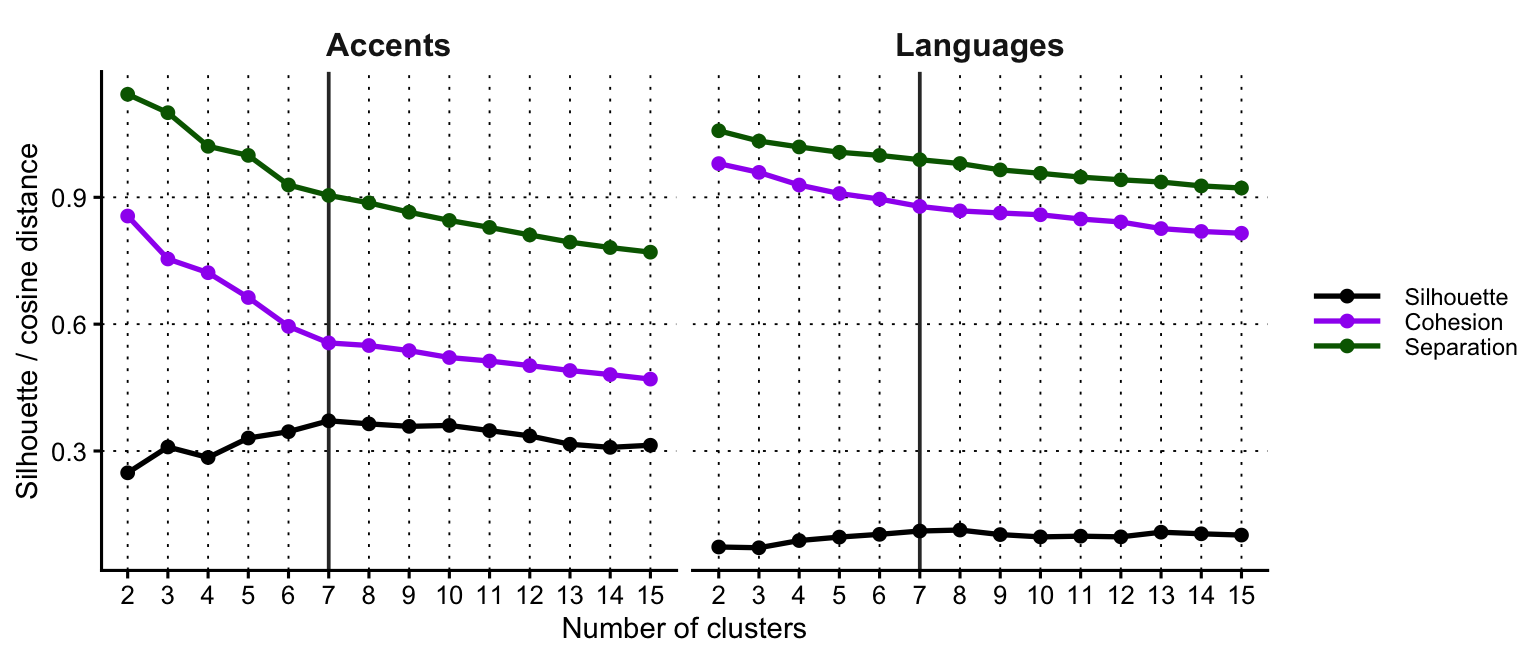}
    \caption{Analysis of emergent HAC-based clustering for accent and language embeddings in terms of silhouette score and its components.}
    \label{fig:cluster_analysis_sihouette}
\end{figure}

\begin{figure}[htbp]
    \centering
    \includegraphics[width=0.9\textwidth]{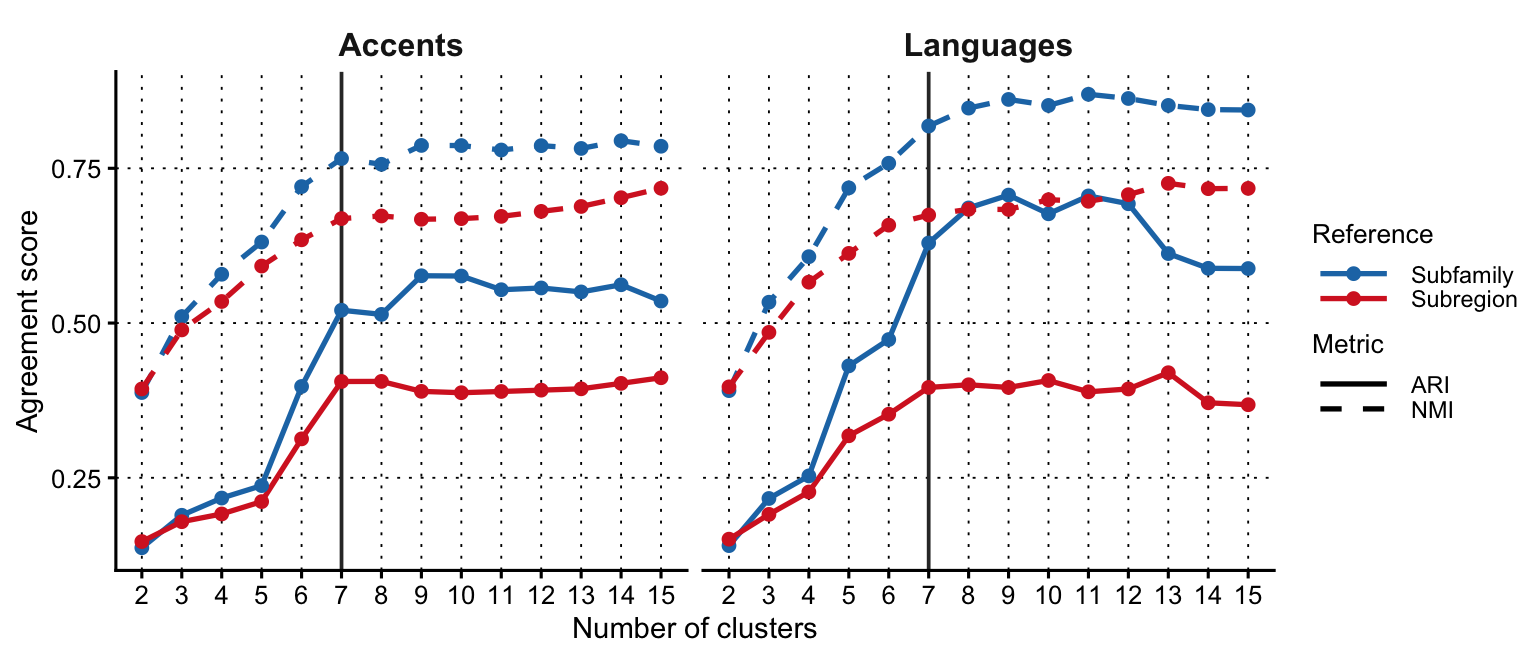}
    \caption{HAC-based clustering for accent and language embeddings: Agreement with ground-truth subfamily and subregion groupings.}
    \label{fig:cluster_analysis_measures}
\end{figure}

Given the observations of both geographical and language-family driven clustering shown in Figures~\ref{fig:accent_dendrogram} and \ref{fig:accents_langs_tsne}, we compared the emergent HAC-based clusters of both language and accent embeddings, separately, in terms of their agreement with ground-truth subregion and (sub)family language groupings (see Table~\ref{tbl:list_of_languages} in Appendix). 

Figure~\ref{fig:cluster_analysis_sihouette} evaluates emergent clustering for a given number of HAC-based clusters (ranging from 2 to 15), separately for accent and language embeddings. The silhouette score is consistently higher for accent based clusters than for languages. The score components, cohesion and separation, corroborate our observation of a tighter within-cluster grouping (consistently lower cohesion score, i.e., greater cohesion for accents than for languages) with comparable inter-cluster separation for the two corpora.  As shown in Figure~\ref{fig:cluster_analysis_measures}, the clusters tend to match better with subfamily than with subregion labels. This is the case for both datasets but even more so for languages, reflecting our results where languages have a high correlation with lexical distances. In fact, ARI and NMI scores for subregion are slightly higher for accents than for languages.

\begin{figure}[htbp]
    \centering
    \includegraphics[width=0.9\textwidth]{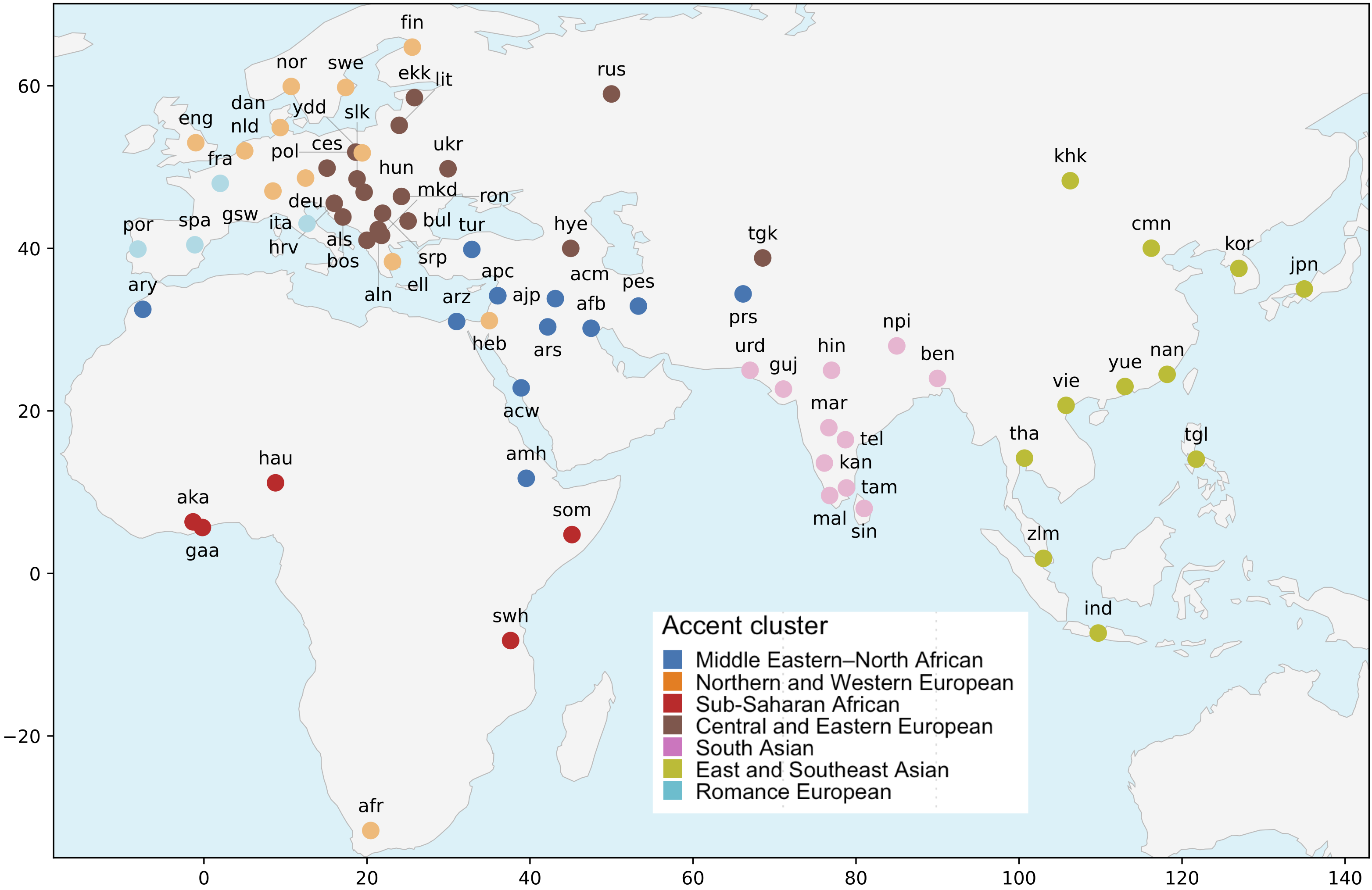}
    \caption{Accent-based agglomerative clustering}
    \label{fig:clustermap}
\end{figure}

As highlighted in Figures~\ref{fig:cluster_analysis_sihouette} and \ref{fig:cluster_analysis_measures}, the highest overall silhouette score has been achieved for \textit{seven} emergent clusters for accent embeddings. Figure~\ref{fig:clustermap} shows these seven clusters superimposed on the map with labels that we manually assigned to them. The clusters primarily group together languages based on geographical areas except in the case of Romance languages which are clustered together as a language subfamily. Except for Romance languages, we labeled each cluster by the corresponding region where the languages are mainly spoken. While for almost all languages, the clusters reflect geographical proximity, there are a few geographical outliers. For example, Yiddish, Hebrew and Afrikaans are in the Northern and Western European cluster, most likely reflecting historical or current contact with those languages, and, potentially, also personal histories of the individual speakers in the SAA database. As shown in the dendrogram in Figure \ref{fig:accent_dendrogram}, Hebrew clusters with English which represents the native, Inner Circle varieties of English in SAA.

\begin{table}
\caption{\label{tab:tab:accent_clusters}Silhouette, cohesion, and separation of the seven emergent accent-based language clusters. The cluster labels assigned manually by the authors.}
\label{tab:cluster_measures}
\centering
\begin{tabular}[t]{lrrrr}
\toprule
Cluster & Languages & Silhouette & Cohesion & Separation\\
\midrule
South Asian & 11 & 0.652 & 0.345 & 1.013\\
Sub-Saharan African & 5 & 0.452 & 0.493 & 0.928\\
East and Southeast Asian & 11 & 0.386 & 0.585 & 0.965\\
Middle Eastern–North African & 11 & 0.348 & 0.595 & 0.926\\
Northern and Western European & 12 & 0.306 & 0.604 & 0.881\\
Central and Eastern European & 18 & 0.269 & 0.619 & 0.852\\
Romance European & 4 & 0.230 & 0.652 & 0.849\\
\bottomrule
\end{tabular}
\end{table}

Table~\ref{tab:cluster_measures} provides further information for the best accent-based clustering visualized in Figure~\ref{fig:clustermap}. Consistently with Figure~\ref{fig:accents_langs_tsne}, it shows that the South Asian cluster with the highest silhouette score and separation value and the lowest cohesion value (highest cohesion) is the best supported cluster by our data, while the European languages clusters are less separated and cohesive. The results also indicate that the East and Southeast Asian cluster is more separated from other clusters but slightly less cohesive than than the Sub-Saharan African one.

\subsection{Phoneme level analyses}

\begin{table}[t] 
\centering 
\caption{Correlations between phoneme-specific distances and geographic, lexical, and genetic distances. Sorted by average correlation across the three metrics. For comparison, correlations derived from pooled embeddings are 0.64 (geo), 0.51 (lex), and 0.76 (gen).}
\label{tbl:phonemes}
\begin{tabular}{lcccclcccc}
\hline
Phoneme & Geo & Lex & Gen & Avg & Phoneme & Geo & Lex & Gen & Avg \\
\hline
a & 0.58 & 0.43 & 0.44 & 0.48 & t & 0.40 & 0.27 & 0.23 & 0.30 \\
\textipa{@} & 0.48 & 0.37 & 0.30 & 0.39 & \textipa{T} & 0.34 & 0.23 & 0.27 & 0.28 \\
i & 0.47 & 0.37 & 0.30 & 0.38 & \textipa{D} & 0.36 & 0.29 & 0.18 & 0.28 \\
\textipa{E} & 0.48 & 0.37 & 0.29 & 0.38 & d & 0.38 & 0.26 & 0.19 & 0.28 \\
\textipa{6} & 0.47 & 0.36 & 0.29 & 0.38 & \textipa{S} & 0.25 & 0.21 & 0.36 & 0.27 \\
\textipa{O} & 0.46 & 0.34 & 0.30 & 0.37 & s & 0.33 & 0.27 & 0.19 & 0.27 \\
\textipa{I} & 0.44 & 0.36 & 0.23 & 0.34 & \textipa{N} & 0.32 & 0.24 & 0.22 & 0.26 \\
u & 0.36 & 0.32 & 0.16 & 0.28 & f & 0.31 & 0.22 & 0.21 & 0.25 \\
\textipa{U} & 0.28 & 0.20 & 0.17 & 0.21 & z & 0.30 & 0.23 & 0.18 & 0.24 \\
\textipa{2} & 0.26 & 0.23 & 0.02 & 0.17 & w & 0.28 & 0.24 & 0.17 & 0.23 \\
\textipa{3} & 0.13 & 0.12 & 0.03 & 0.09 &  t\textipa{S} & 0.27 & 0.20 & 0.22 & 0.23 \\
\multicolumn{5}{c}{\textit{Consonants}} & p & 0.29 & 0.25 & 0.12 & 0.22 \\
l & 0.43 & 0.37 & 0.28 & 0.36 & v & 0.23 & 0.21 & 0.18 & 0.20 \\
n & 0.44 & 0.33 & 0.29 & 0.35 & k & 0.24 & 0.18 & 0.16 & 0.20 \\
m & 0.37 & 0.26 & 0.35 & 0.32 & b & 0.25 & 0.21 & 0.07 & 0.18 \\
r & 0.41 & 0.31 & 0.25 & 0.32 & g & 0.20 & 0.17 & 0.11 & 0.16 \\
\hline
\end{tabular}
\end{table}

Table \ref{tbl:phonemes} shows correlations between embedding distances and geographical, lexical and genetic distances for phoneme-accent representations, for vowels and consonants separately. In terms of vowels, for all metrics the highest correlation is with /a/. For consonants it is /n/ for geographical, /l/ for lexical and /\textipa{S}/ for genetic distances. On the other hand, the vowel /3/ and consonant /g/ have the lowest correlations. Genetic distances generally have a lower correlation with the phoneme distances than geographical and lexical distances do. This is the case for all phonemes except /m/, /\textipa{T}/, /\textipa{S}/, and / t\textipa{S}/. 

\begin{figure}[htbp]
    \centering
    \includegraphics[width=0.45\textwidth]{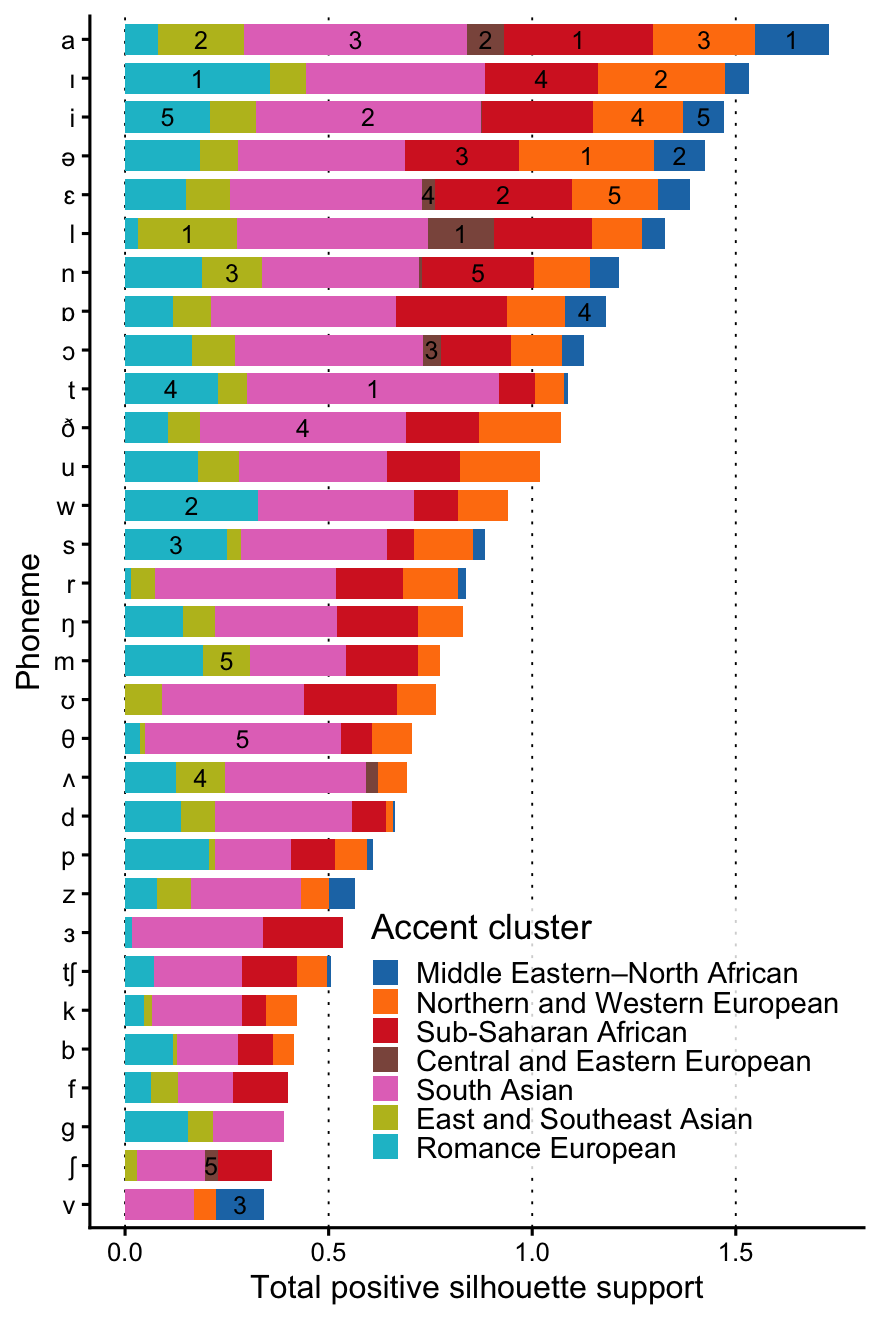}    
    \caption{Positive silhouette support for phonemes with regard to accent clusters.}
    \label{fig:phoneme_support}
\end{figure}

To investigate the contribution of individual phonemes to the observed cluster structure, we calculated silhouette coefficients separately for each phoneme-specific distance matrix, using the seven clusters shown in Figure~\ref{fig:clustermap}. For each phoneme, we retained only positive silhouette coefficients and summed them within each cluster. Figure~\ref{fig:phoneme_support} presents these cumulative positive silhouette scores as stacked bars, with each segment representing the contribution of a particular cluster. This allows us to identify which phonemes provide the strongest support for the overall clustering structure and how that support is distributed across clusters. The numbers on the bars denote the top 5 contributing phonemes for each cluster. In line with Figure \ref{tbl:phonemes}, /a/ generally contributes most to variation across clusters, being the top contributor for Middle-Eastern and North African as well as for Sub-Saharan African clusters. For the Romance cluster, /a/ does not contribute much, whereas /\textipa{I}/ contributes the most. For the East and Southeast Asian cluster, /l/ contributes the most, and for the South Asian cluster, /t/, contributes the most. The South Asian cluster is strongly supported across the phonemes.

\begin{figure}[htbp]
    \centering
    \includegraphics[width=1\textwidth]{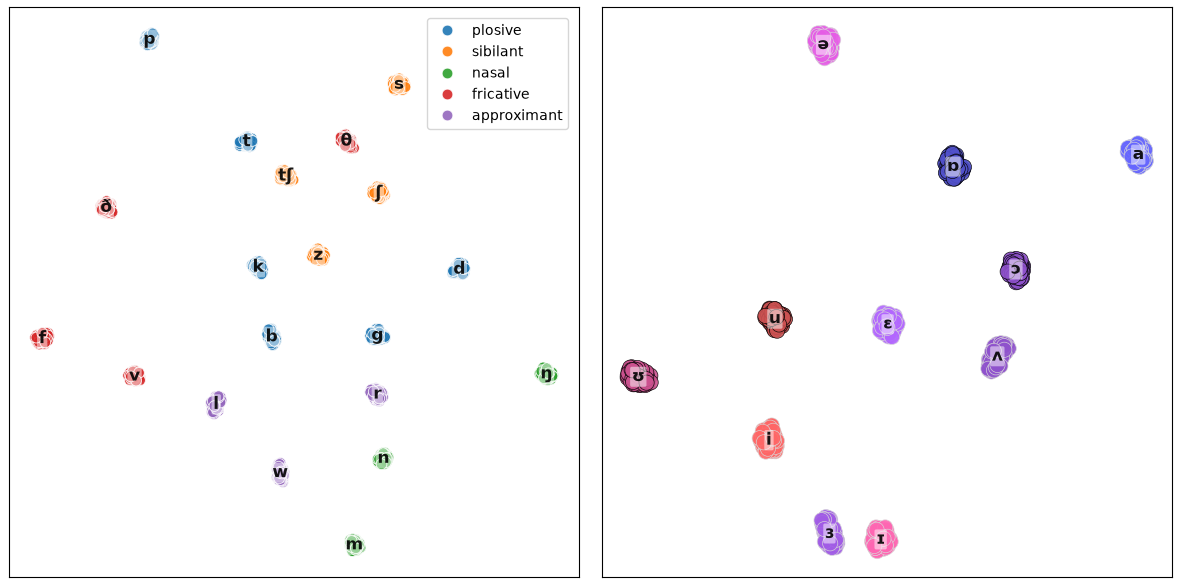}
    \caption{UMAP (with 300 neighbors) plots of consonants (left) and vowels (right) from accent-phoneme representations. Consonants are colored by manner of articulation. The vowels are colored by openness (blue to red) and frontness (brightness). Rounded vowels have black edges.}
    \label{fig:phoneme_space}
\end{figure}

Figure \ref{fig:phoneme_space} shows scatter plots for vowels and consonants based on UMAP (with 300 neighbors) on raw embeddings without normalization. The consonants are colored by their manner of articulation. The vowels are colored on openness (blue for openness, red for closedness) and frontness (light colors for frontness, dark colors for backness), and rounded vowels have black edges. The phoneme-accent representations are tightly clustered based on the phoneme (the average silhouette score for phonemes in these representations is $\sim$0.73) and similarly articulated phonemes tend to cluster closer to each other. This shows that the phoneme-based embeddings clearly separate the phonemes, reflect their phonetic characteristics, and only subsequently the other possible sources of variation present in the recordings.

\begin{figure}[htbp]
    \centering
    \includegraphics[width=1\textwidth]{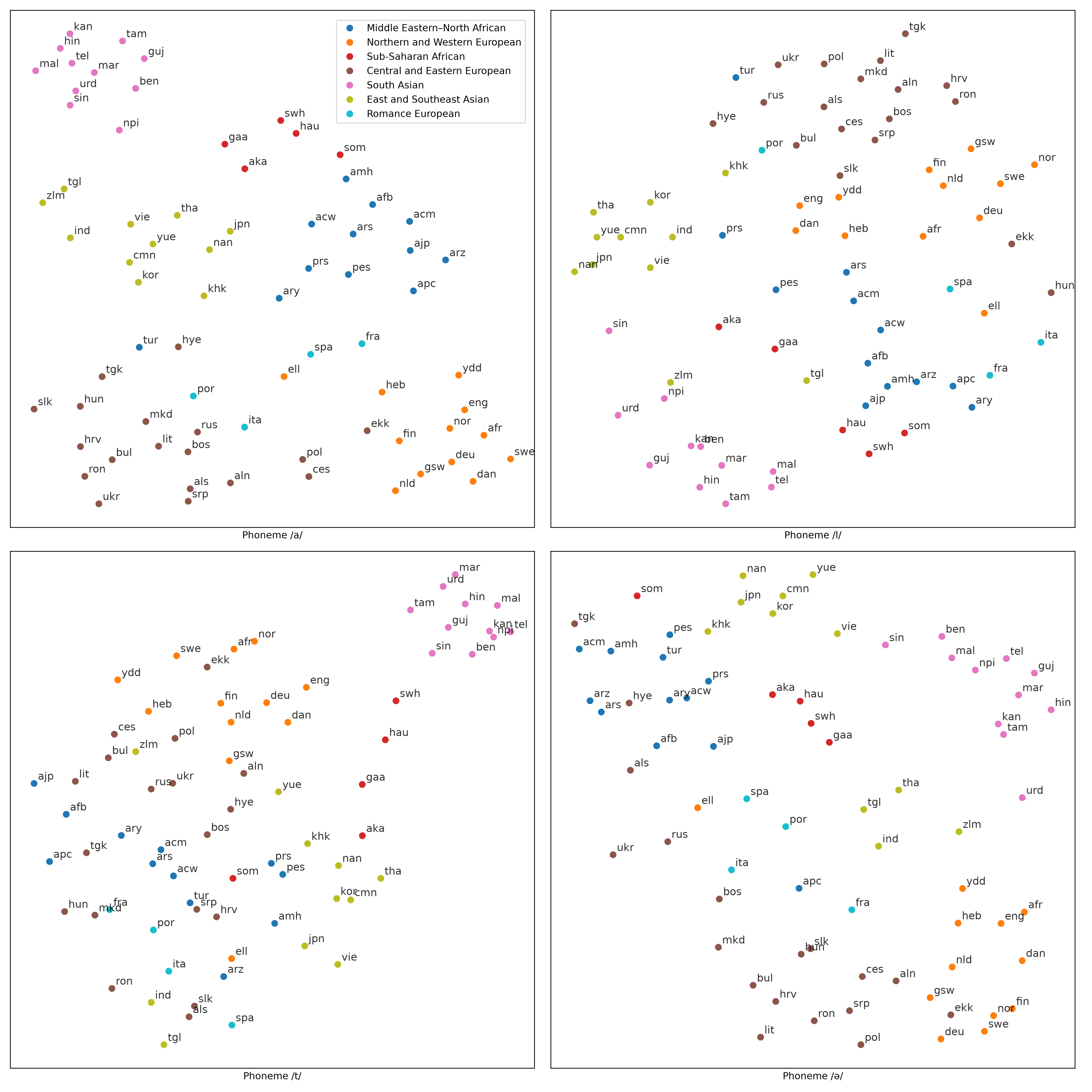}
    \caption{UMAP (with all points as neighbors) plots of /a/, /t/, /l/ and /\textipa{@}/ colored based on the 7 hierarchical clusters.}
    \label{zoomed_phoneme_space}
\end{figure}

Figure~\ref{zoomed_phoneme_space} shows UMAP (with all points as neighbors) plots for phonemes /a/, /t/, /l/ and /\textipa{@}/ separately, effectively zooming in into the clusters shown in Figure~\ref{fig:phoneme_space}. Each phoneme space was scaled separately in the following way. To avoid skewing the normalization by overrepresented languages, we first computed means for each language and then averaged them across languages for mean centering. The plot is colored on the seven clusters established earlier. In each plot, South Asian languages form their own cluster. Subplots /a/ and /l/ show the clearest clustering across languages, with /l/ separating a subset of East Asia languages. Subplot /t/ shows much less clear clusters outside of South Asia and Northern Europe, with the South Asia cluster clearly separated from the rest. Especially Eastern European, Northern African and Western Asian languages are scattered. Subplot /\textipa{@}/ keeps, e.g., Northern and Central European languages together, but disperses Eastern European languages and splits Austronesian languages of Southeast Asia from other East and Southeast Asian languages.

\section{Discussion}\label{sec:discussion}

Our results suggest that L2 English speech, as encoded by S3M embeddings, retains traces reflecting L1 phonology and phonetic detail, the role of English in the society, and the contact situation of speaker populations. This is true to the extent that the accents are not only grouped into geographically meaningful clusters, but more often than not, even fine-grained relationships between specific L2 accents reflect geographical proximity. We also find that different phonemes contribute to different geographical clusters, paving way for interpretability of linguistic distances derived from S3Ms. In line with previous studies, these relationships are clearest in the intermediate layers of the pretrained model and remain apparent in the intermediate to later layers after LID fine-tuning. This suggests that these layers are particularly sensitive to linguistically meaningful variation, although LID fine-tuning provides little benefit for capturing relationships among L2 English accents.

To a degree, the accents are encoded similarly to their corresponding L1s in the optimal layer of the pretrained model. In many cases, the nearest neighbor in the embedding space for languages is in fact their accent counterpart, as shown in Figure \ref{fig:accents_langs_tsne}. Furthermore, pairwise distances among mean-pooled language representations from Common Voice and the corresponding L1-based accent representations from SAA show relatively strong correlations in layers around the optimal one (layers 10--30 of the pretrained model), but much weaker correlations in the early and late layers. This is particularly interesting considering the different sources of variation in the two corpora. While Common Voice embeddings may reflect a wide range of language-specific properties, including phoneme inventories, phonotactics, and potentially lexical and morphological regularities, SAA recordings contain the same English paragraph, largely controlling for differences in linguistic content and restricting linguistic variation primarily to pronunciation. Both corpora nevertheless contain speaker-specific and recording-related variation. The correspondence between their representations in the intermediate layers therefore suggests that these layers capture aspects of linguistic structure that persist across different speech contexts, potentially reflecting L1 phonetic and phonological characteristics also manifested in L2 English pronunciation. 

The different sources of variation in the two corpora may also help explain the contrasting clustering results depicted in Figures~\ref{fig:silhouettes} and \ref{fig:cluster_analysis_sihouette}. At the level of individual recordings, CV exhibits substantially clearer separation by language, particularly after LID fine-tuning, whereas SAA recordings show little separation according to speakers' L1s. However, when representations are averaged by language or L1 and clustered using HAC, a contrasting pattern emerges, with SAA yielding substantially more cohesive clusters. While our previous work demonstrated that CV representations reflect linguistic relationships \citep{toro2025neighbors}, these relationships may be less amenable to discrete clustering due to the multiple dimensions of linguistic variation encoded by the models and present in the corpus. The higher correlations with lexical distances observed for CV are consistent with this interpretation, suggesting that lexical differences may contribute to the relationships captured by its representations. Conversely, the stronger correlations with population genetic distances observed for SAA suggest that L2 accent similarities may more closely reflect historical relationships and contact among speaker populations than linguistic relatedness alone. The more restricted sources of linguistic variation in SAA may thus allow shared regional phonetic characteristics to emerge as more cohesive clusters, potentially reflecting both similarities among the underlying L1 phonologies and convergence among regional varieties of English.

The seven emergent clusters group accents into distinct geographical regions that to some extent align with what could be described as a common perception of English accents and support the idea of similects together forming regional cross-linguistic Englishes. The cluster quality in terms of cohesion and separation corroborates the idea of a continuum of concentric circles of Englishes. The most cohesive and best separated is the South Asian cluster, mostly represented by India where English has an official status and is routinely used in daily communication, including government level, schooling and media. Indian English is an established variety of the language rather than a learner accent in the same sense as, say, French or German accents are. The second is the Sub-Saharan African cluster. Of the Sub-Saharan African languages, most (Swahili, Kikuyu, Yoruba, Akan and Ga) are spoken in countries where English is an official language. Next are East and Southeast Asian and Middle Eastern–North African clusters. Both of them contain languages spoken in countries that were at one point or another colonized by the British. On the other side, the three European clusters are the least cohesive and least separated, with Romance at the very end. It seems that varieties nearer to the center of the concentric circle of Englishes form clearer cross-linguistic clusters, and those further from the center do not, more reflecting their specific L1 languages. However, as the dendrogram shows, the fine-grained relationships are not completely dissolved into uniform ``South Asian'', ``Eastern European'' or ``North African'' clusters.

The phoneme level analyses (as shown in Figures \ref{fig:phoneme_space} and \ref{zoomed_phoneme_space}) suggest that phoneme identity is the strongest signal in the individual embeddings but within-phoneme \textit{phonetic} differences exhibit accent variation, further confirmed by the correlations between specific phonemes and geographical, lexical and genetic distances. The South Asian cluster exhibits substantially more consistent support across phonemes than any other cluster, suggesting that these Outer Circle Englishes may have developed shared linguistic norms that transcend differences in speakers' L1 backgrounds. The phoneme /t/ contributes the most to the South Asian cluster, reflecting the retroflex realization of the phoneme in many South Asian Englishes. Other phonemes suggest linguistically interpretable variation as well. For example, the /l/ of East and Southeast Asian accents is in line with many of those languages treating /r/ and /l/ as allophones. Romance languages are supported most by /\textipa{I}/. These languages do not have an /i/-/\textipa{I}/ distinction and /\textit{I} is often pronounced as /i/. On the other hand, /a/ contributes heavily to all clusters except Romance European and does not offer such specific interpretability. The Middle Eastern–North African cluster having it as the strongest contributor could be due to the limited vowel inventory of many Semitic languages. However, this is pure speculation. More in-depth analyses of specific segmental level variation in terms of relationships between accents was not in the scope of this study, but our results serve as a proof-of-concept for exploring interpretable features for speech-based language typology.

While our results are promising and suggest interpretable phonetic variation, results obtained from a black-box neural network model cannot be taken as the ground truth and need to be critically examined. There are still many open questions left. Some of the observed patterns may also stem from extra-linguistic factors.  We did not filter the data on metadata such as duration of living in an English speaking country or age of onset for learning English. The speakers may vary from native-level speakers to recent learners, and those skill-levels affect how much of the L1 signal is retained. Furthermore, the education system and the presence of another dominant language may influence the accents. This could be the case in countries where colonial powers have imposed a language, such as Spanish or French, on the local population and where school system still uses the colonial language over the local one. This seems to be the case with Spanish and Catalan clustering with Miskito in Figure~\ref{fig:accent_dendrogram}. There may also be variation that is unaccounted for by our analyses: For example, speakers with an L1 that does not use a Latin script may not be as used to reading English than speakers with L1 backgrounds that do. This however, does not seem to systematically affect classification accuracy (as shown in Figure \ref{fig:lid_accuracy} in the Appendix) for, e.g., Russian, Mandarin Chinese, Japanese or other non-Latin scripted languages.

Although the S3M models have been primarily developed and trained for technological applications, our results show that they can also be used for theoretical analyses of spoken language. Future work should focus on identifying and interpreting the various sources of variation in the embeddings, ranging from speakers’ idiosyncrasies and backgrounds to linguistic content. A better understanding of these sources would help researchers control for or remove unwanted variation in linguistic analyses, while also enabling the presented methodology to study that same variation in its own right.

\clearpage 

\appendix

\section{Appendix}\label{appendix}

Table \ref{tbl:list_of_languages} shows a list of all the languages in SAA. The table includes their ISO codes, language family (sub-family in the case of Indo-European languages), and whether they are included in the CV, Glottolog, ASJP and GeLaTo datasets.

\begin{longtable}{llllccc}
\caption{Languages included in the study. All languages here are included in ACC corpus.} 
\label{tbl:list_of_languages} \\
\toprule
ISO & Language & (Sub)Family & Subregion & CV & GeLaTo & Phon \\
\midrule
\endfirsthead
\toprule
ISO & Language & (Sub)Family & Subregion & CV & GeLaTo & Phon \\
\midrule
\endhead
\bottomrule
\endfoot

acm & Gilit Mesopotamian Arabic & Afro-Asiatic & Western Asia &  &  & X \\
acw & Hijazi Arabic & Afro-Asiatic & Western Asia &  &  & X \\
afb & Gulf Arabic & Afro-Asiatic & Western Asia &  &  & X \\
afr & Afrikaans & Germanic & Southern Africa & X &  & X \\
ajp & Levantine Arabic & Afro-Asiatic & Western Asia &  &  & X \\
aka & Akan & Atlantic-Congo & Western Africa &  &  & X \\
aln & Gheg Albanian & Albanian & Southern Europe &  &  & X \\
als & Northern Tosk Albanian & Albanian & Southern Europe &  &  & X \\
amh & Amharic & Afro-Asiatic & Eastern Africa & X & X & X \\
apc & Levantine Arabic & Afro-Asiatic & Western Asia &  &  & X \\
ars & Najdi Arabic & Afro-Asiatic & Western Asia &  &  & X \\
ary & Moroccan Arabic & Afro-Asiatic & Northern Africa &  &  & X \\
arz & Egyptian Arabic & Afro-Asiatic & Northern Africa &  &  & X \\
bam & Bambara & Mande & Western Africa &  &  &  \\
ben & Bengali & Indic & Southern Asia & X & X & X \\
bod & Tibetan & Sino-Tibetan & Eastern Asia &  &  &  \\
bos & Bosnian Standard & Slavic & Southern Europe &  &  & X \\
bul & Bulgarian & Slavic & Eastern Europe & X &  & X \\
cat & Catalan & Romance & Southern Europe & X & X &  \\
ces & Czech & Slavic & Eastern Europe & X & X & X \\
cmn & Mandarin Chinese & Sino-Tibetan & Eastern Asia & X & X & X \\
dan & Danish & Germanic & Northern Europe & X &  & X \\
deu & German & Germanic & Western Europe & X & X & X \\
ekk & Estonian & Uralic & Northern Europe & X & X & X \\
ell & Modern Greek & Greek & Southern Europe & X &  & X \\
eng & English & Germanic & Northern Europe & X &  & X \\
fas & Persian & Isolate & Southern Asia &  &  &  \\
fil & Filipino & Austronesian & South-eastern Asia &  &  &  \\
fin & Finnish & Uralic & Northern Europe & X & X & X \\
fra & French & Romance & Western Europe & X & X & X \\
gaa & Ga & Atlantic-Congo & Western Africa &  &  & X \\
gsw & Central Alemannic & Germanic & Western Europe &  &  & X \\
guj & Gujarati & Indic & Southern Asia &  &  & X \\
hat & Haitian & Romance & Caribbean &  &  &  \\
hau & Hausa & Afro-Asiatic & Western Africa & X &  & X \\
heb & Modern Hebrew & Afro-Asiatic & Western Asia & X &  & X \\
hin & Hindi & Indic & Southern Asia & X &  & X \\
hrv & Croatian Standard & Slavic & Southern Europe &  &  & X \\
hsn & Xiang Chinese & Sino-Tibetan & Eastern Asia &  &  &  \\
hun & Hungarian & Uralic & Eastern Europe & X & X & X \\
hye & Eastern Armenian & Armenian & Western Asia & X & X & X \\
ind & Standard Indonesian & Austronesian & South-eastern Asia & X &  & X \\
ita & Italian & Romance & Southern Europe & X & X & X \\
jpn & Japanese & Japonic & Eastern Asia & X &  & X \\
kan & Kannada & Dravidian & Southern Asia &  &  & X \\
kat & Georgian & Kartvelian & Western Asia & X & X &  \\
khk & Halh Mongolian & Mongolic-Khitan & Eastern Asia &  &  & X \\
khm & Central Khmer & Austroasiatic & South-eastern Asia &  &  &  \\
kik & Kikuyu & Atlantic-Congo & Eastern Africa &  &  &  \\
kmr & Northern Kurdish & Iranian & Western Asia & X & X &  \\
kor & Korean & Koreanic & Eastern Asia & X & X & X \\
kri & Krio & Germanic & Western Africa &  &  &  \\
lit & Lithuanian & Slavic & Northern Europe & X & X & X \\
mal & Malayalam & Dravidian & Southern Asia & X &  & X \\
mar & Marathi & Indic & Southern Asia & X &  & X \\
miq & Mískito & Misumalpan & Central America &  &  &  \\
mkd & Macedonian & Slavic & Southern Europe & X &  & X \\
nan & Min Nan Chinese & Sino-Tibetan & Eastern Asia &  &  &  \\
nld & Dutch & Germanic & Western Europe & X &  & X \\
nor & Norwegian & Germanic & Northern Europe &  &  & X \\
npi & Nepali & Indic & Southern Asia &  &  & X \\
pan & Eastern Panjabi & Indic & Southern Asia & X & X &  \\
pbt & Southern Pashto & Iranian & Southern Asia &  &  &  \\
pes & Western Farsi & Iranian & Southern Asia & X & X & X \\
pnb & Western Panjabi & Indic & Southern Asia &  &  &  \\
pol & Polish & Slavic & Eastern Europe & X & X & X \\
por & Portuguese & Romance & Southern Europe & X &  & X \\
ron & Romanian & Romance & Eastern Europe & X & X & X \\
rus & Russian & Slavic & Eastern Europe & X & X & X \\
sin & Sinhala & Indic & Southern Asia &  &  & X \\
slk & Slovak & Slavic & Eastern Europe & X &  & X \\
som & Somali & Afro-Asiatic & Eastern Africa &  &  & X \\
spa & Spanish & Romance & Southern Europe & X &  & X \\
srp & Serbian Standard & Slavic & Southern Europe & X &  & X \\
swe & Swedish & Germanic & Northern Europe & X &  & X \\
swh & Swahili & Atlantic-Congo & Eastern Africa & X &  & X \\
tam & Tamil & Dravidian & Southern Asia & X &  & X \\
tel & Telugu & Dravidian & Southern Asia &  &  & X \\
tgk & Tajik & Iranian & Central Asia &  &  & X \\
tha & Thai & Tai-Kadai & South-eastern Asia & X & X & X \\
tir & Tigrinya & Afro-Asiatic & Eastern Africa &  &  &  \\
tur & Turkish & Turkic & Western Asia & X & X & X \\
uig & Uighur & Turkic & Eastern Asia & X & X &  \\
ukr & Ukrainian & Slavic & Eastern Europe & X & X & X \\
urd & Urdu & Indic & Southern Asia & X &  & X \\
vie & Vietnamese & Austroasiatic & South-eastern Asia & X & X & X \\
wuu & Wu Chinese & Sino-Tibetan & Eastern Asia &  &  &  \\
ydd & Eastern Yiddish & Germanic & Eastern Europe &  &  & X \\
yor & Yoruba & Atlantic-Congo & Western Africa & X & X &  \\
yue & Yue Chinese & Sino-Tibetan & Eastern Asia & X &  & X \\
zlm & Central Malay & Austronesian & South-eastern Asia &  &  & X \\

\bottomrule
\end{longtable}

Figure \ref{fig:lid_accuracy} shows the classification accuracy for L2 Englishes classified as English from the \textit{mms-lid-256} model used in this study. The colors indicate the proportion of samples correctly classified as English by the model, blue denoting high and red denoting low accuracy.

\begin{figure}[htbp]
    \centering
    \includegraphics[width=1\textwidth]{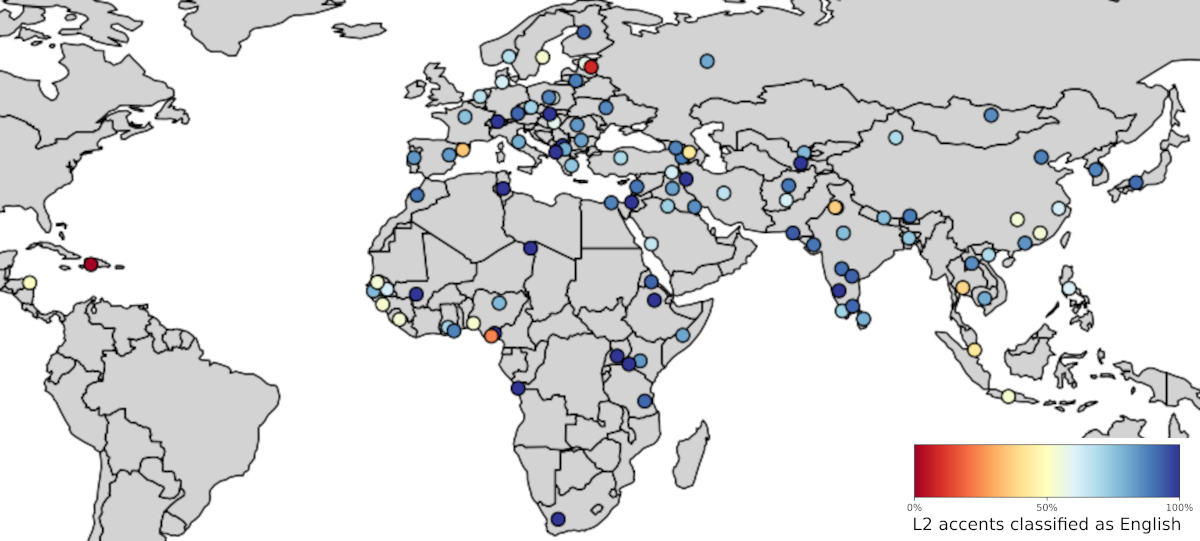}
    \caption{LID accuracy of English accents of the SAA dataset using the \textit{mms-lid-256} model. Colors indicate the proportion of samples classified as English, from high (blue) to low (red).}\label{fig:lid_accuracy}
    \label{fig:lid_accuracy}
\end{figure}

\printcredits

\section{Declaration of generative AI and AI-assisted technologies in the manuscript preparation process.}

During the preparation of this work the authors used large language models through OpenAI Chat (GPT-6.2) and Microsoft Copilot for writing software and editing the manuscript. After using this service, the authors reviewed and edited the content as needed and take full responsibility for the content of the published article.

\bibliographystyle{cas-model2-names}

\bibliography{cas-refs}



\end{document}